%% file: main.tex
\ifdefined\XeTeXversion\else\ifdefined\pdfoutput\pdfoutput=1\fi\fi 
\documentclass[11pt]{article}
\PassOptionsToPackage{hyphens}{url}  
\usepackage[preprint]{acl}
\usepackage{times}
\usepackage[T1]{fontenc}
\usepackage[utf8]{inputenc}
\usepackage{latexsym}
\usepackage{amsmath,amssymb}
\usepackage{microtype}
\usepackage{graphicx}
\usepackage{booktabs}
\usepackage{array}
\usepackage{enumitem}
\usepackage{listings}
\usepackage{soul}
\usepackage{algorithm}
\usepackage{algpseudocode}
\usepackage{placeins}
\hypersetup{pdftitle={Try Before You Write: Self-Editing of Small Open-Weight Language Models with Trial Forward Passes}}

\setlist{itemsep=1pt,topsep=3pt,parsep=0pt,leftmargin=1.2em}

\lstdefinestyle{program}{basicstyle=\fontsize{6.6}{7.8}\selectfont\ttfamily,breakatwhitespace=false}
\newcommand{\appendixbreak}{\par}  
\newenvironment{widetable}[1][t]{\begin{table*}[tp]}{\end{table*}}
\newenvironment{widefigure}[1][t]{\begin{figure*}[tp]}{\end{figure*}}

\makeatletter

\newcommand{\narrowwidth}{\linewidth}  
\newcounter{finding}
\newcommand{\finding}[2]{\refstepcounter{finding}\paragraph{Finding \thefinding: #2}\label{#1}}
\ifacl@anonymize\else\hypersetup{pdfauthor={Navapat Nananukul, Mayank Kejriwal}}\fi
\makeatother

\title{Self-Editing of Small Open-Weight\\Language Models with Trial Forward Passes}
\author{Navapat Nananukul\textsuperscript{1} \qquad Mayank Kejriwal\textsuperscript{1,2}\\[2pt]
\normalfont\textsuperscript{1}University of Southern California \qquad \normalfont\textsuperscript{2}GRAIL AI\thanks{\url{https://aiscientists.grailai.io}}}

\begin{document}
\maketitle
\input{body}
\end{document}

%% file: body.tex
\definecolor{gaingreen}{RGB}{0,125,60}
\definecolor{lossred}{RGB}{190,30,45}
\begin{abstract}
Weight-space programming (WSP) changes the capability of a trained model by editing its weights with short programs, skipping costly training. A strong language model can now read the weights of an open-weight model and write programs to edit them. In recursive self-improvement (RSI), a model improves itself round after round, building on the results of its earlier attempts and keeping only what raises its score. In this paper, we combine the two areas in self-editing using small open-weight models. We propose \emph{HindsightEdit} and \emph{ForesightEdit}, two closely related variants of self-editing that guide the writing model. The first tells it why earlier edits failed, and the second lets the editor models try candidate editing program on itself with real forward passes before applying a change. Over four classification tasks, ForesightEdit raises the accuracy of Qwen3.5-4B and 9B by 12 to 13 points on average and HindsightEdit by 6 to 8, against 4 to 7 for the plain RSI loop.
\end{abstract}

\section{Introduction}

Using a strong language model to edit the weights of an open-weight model has recently become an alternative way to change what a language model does. In weight-space programming (WSP), the strong model reads a network's weights and writes short programs that change them directly \citep{takehi2026sparks}, which avoids the expense of retraining or fine-tuning, since no gradient step is taken. Self-editing removes the strong model as well. The model whose weights are edited also writes the edits, round after round, which makes it a form of recursive self-improvement (RSI) that a small open-weight model can run on its own. However, self-editing has seen limited and mixed evaluation. Recent preprints report gains for some model sizes and failures for others \citep{ling2026selfwsp,fan2026rewrite,zhang2026recursive}, and leave two questions open. The first is how much of a gain is the simplest correction that the score allows, and the second is what a kept edit does to abilities that the loop never scores. Self-editing also has a difficulty of its own. A program that edits weights cannot run the model, so the writer must guess what a change will do to its own answers.

\begin{widefigure}[t]
\centering
\includegraphics[width=\linewidth]{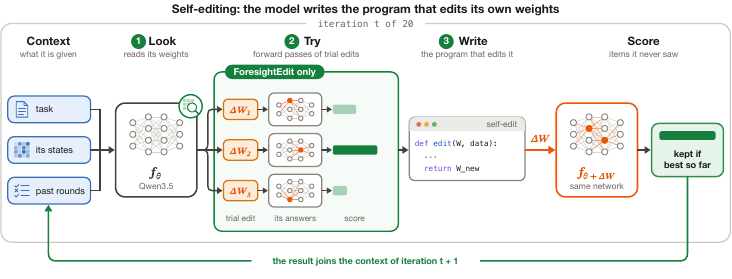}
\caption{\textbf{Self-editing with ForesightEdit}, after Figure~1 of \citet{zweiger2025seal}. In each iteration the model measures its weights with read-only programs (Look), sends trial edits that are answered with real forward passes (Try), and writes the program that edits it (Write). The edit is kept if its score on held-out items is the best so far, and the result joins the next iteration's context. HindsightEdit skips Look and Try and adds one paragraph of hints; the RSI baseline has neither. The networks are sketches.}
\label{fig:method}
\end{widefigure}

In this work, we introduce \emph{HindsightEdit} and \emph{ForesightEdit}, two closely related variants of one approach to RSI by self-editing that guide the model writing the edits (Figure~\ref{fig:method}). Both run the same loop, in which (i) a language model edits its own weights and keeps an edit only if its score on held-out items improves, (ii) both call no other model and take no gradient step, and (iii) they differ only in where the guidance comes from. HindsightEdit looks back. It adds one paragraph of hints to the model's context that states what made earlier edits fail. ForesightEdit looks ahead and replaces the guess with a measurement. The model inspects its weights with read-only programs (Look), tries candidate edits on itself with real forward passes (Try), and only then writes the edit (Write). We compare both with the plain RSI loop, the RSI baseline, using three small open-weight models, Qwen3.5-0.8B, 4B and 9B, on four classification tasks, price prediction and math reasoning. We set every gain beside a reference that changes no weight. Specific contributions include:
\begin{itemize}
\item We propose HindsightEdit and ForesightEdit, two closely related variants of self-editing that guide the model writing the edits. The first is informed by why earlier edits failed, and the second by trial forward passes on the model itself.
\item We formalize self-editing as an RSI loop (Section~\ref{sec:background}) and introduce a decomposition that separates the gain of an edit from the gain available without editing any weight (Section~\ref{sec:criteria}).
\item We evaluate both variants on six tasks with three small open-weight models. Over four classification tasks, ForesightEdit improves held-out balanced accuracy by $+12.2$ (Qwen3.5-4B) and $+12.8$ (9B) points on average, against $+6.6$ and $+4.4$ for the plain RSI loop.
\item We analyze the limits of self-editing and find that Qwen3.5-0.8B is too small to edit itself, since in the same 20 rounds it improves on none of the five tasks on which it was run.
\end{itemize}

\section{Background}
\label{sec:background}

\subsection{Weight editing by programs}
\label{sec:editing}

A language model $f_\theta$ with weights $\theta$ assigns a probability to each next token. A \emph{weight edit} replaces trained weights $\theta_0$ by $\theta=\theta_0+\Delta$. Methods differ in what produces $\Delta$. Gradient steps in fine-tuning and LoRA \citep{hu2022lora}, or a least-squares problem solved in closed form in knowledge editing \citep{meng2022rome,meng2023memit,fang2025alphaedit}. In weight-space programming \citep{takehi2026sparks}, $\Delta$ is the output of a program $\pi$ written by a language model,
\begin{equation}
\theta \;=\; \pi(\theta_0, D), \qquad \Delta \;=\; \pi(\theta_0, D)-\theta_0 ,
\label{eq:program}
\end{equation}
where $D$ is data recorded from $f_{\theta_0}$, here its residual stream on training examples. The program is ordinary code on named tensors; it takes no gradient and cannot run $f$.

The program is found by search. Given a score $S(\theta;\mathcal{K})$ on a keep set $\mathcal{K}$ and an editor $E$, in each of $T$ rounds the editor reads a context $c_t$, the instructions and the reports of earlier rounds, and writes a program that is applied to the unedited weights. The loop keeps the best edit so far:
\begin{equation}
\begin{gathered}
\pi_t \sim E(\,\cdot \mid c_t), \qquad \theta_t=\pi_t(\theta_0,D),\\[2pt]
\theta^{\ast}_t=\begin{cases}\theta_t & \text{if } S(\theta_t;\mathcal{K})>S(\theta^{\ast}_{t-1};\mathcal{K}),\\[2pt] \theta^{\ast}_{t-1} & \text{otherwise,}\end{cases}
\end{gathered}
\label{eq:loop}
\end{equation}
with $\theta^{\ast}_0=\theta_0$. We call $\theta^{\ast}_T$ the \emph{kept edit} of a run. Its keep-set score never falls by construction, so a gain has to be read on examples the loop never scored.

\subsection{Self-editing}
\label{sec:self}

In the work above the editor is another, larger model. In \emph{self-editing} the program of round $t$ is sampled from the edited model itself,
\begin{equation}
\pi_t \sim f_{\theta^{w}_t}(\,\cdot \mid c_t), \qquad \theta_t=\pi_t(\theta_0,D),
\label{eq:self}
\end{equation}
where $\theta^{w}_t$ are the weights the writer runs on, namely $\theta_0$ with a \emph{fixed writer}, and $\theta^{\ast}_{t-1}$ with a \emph{recursive writer}, where a kept edit changes the model that writes the next program. Eq.~\eqref{eq:self} is a loop of recursive self-improvement. Round after round, the model writes edits to its own weights from the results of its earlier edits and keeps those that raise its score. With nothing in $c_t$ but the task, the data and the round reports, it is the plain RSI loop, which we call the \emph{RSI baseline}. The \emph{yield} of a model is the share of its replies that contain a program which runs and returns an admissible edited model.

\section{Method}
\label{sec:method}

We guide the model that writes the edits. HindsightEdit and ForesightEdit are two closely related variants of this approach. Both run the loop of Eq.~\eqref{eq:self} with the same data, score and keep rule, and change only the context $c_t$ that the model reads before it writes. They differ in the source of the guidance, earlier failures in one and trial measurements in the other (Figure~\ref{fig:method}).

\subsection{HindsightEdit}
\label{sec:hindsight}

HindsightEdit adds one paragraph of hints to the context, which states what made earlier self-edits fail. The failures are edits too small to move the answer, and read-outs fitted so closely that they memorise the training items. The paragraph is fixed before a run and costs no computation.

\subsection{ForesightEdit}
\label{sec:trial}

The program of Eq.~\eqref{eq:program} cannot run the model, so the writer has to predict from $D$ what a change will do to its own answers. ForesightEdit gives it that measurement in three steps per round (Algorithm~\ref{alg:loop}).
\begin{itemize}
\item \textbf{Look.} The model runs read-only programs $q(\theta_0,D)$ and reads what they print.
\item \textbf{Try.} It sends trial edits $\tilde\pi_j$. Each is applied, the edited model answers items of an inspect set $\mathcal{I}$ with real forward passes, and the model sees the results. A trial is never kept.
\item \textbf{Write.} It writes the round's program $\pi_t$, which must name the trial it rests on.
\end{itemize}
At least one trial has to run in a round before the model may write, and the model keeps a notebook of what its trials showed, which it reads in later rounds.

\begin{algorithm}[t]
\caption{Self-editing with ForesightEdit}
\label{alg:loop}
\small
\begin{algorithmic}[1]
\Require $\theta_0$, data $D$, sets $\mathcal{I},\mathcal{K}$, rounds $T$
\State $\theta^{\ast}\gets\theta_0$;\ \ $H\gets\varnothing$
\For{$t=1,\dots,T$}
  \State $H\gets H\cup\textsc{Look}(\theta_0,D)$
  \State $H\gets H\cup\textsc{Try}(\theta_0,D,\mathcal{I})$
  \State $\pi_t\sim f_{\theta^{w}}(\,\cdot\mid H)$;\ \ $\theta_t\gets\pi_t(\theta_0,D)$ \Comment{Write}
  \If{$S(\theta_t;\mathcal{K})>S(\theta^{\ast};\mathcal{K})$} $\theta^{\ast}\gets\theta_t$
  \EndIf
  \State $H\gets H\cup\{(\pi_t,S(\theta_t;\mathcal{K}))\}$
\EndFor
\State \Return $\theta^{\ast}$
\end{algorithmic}
\end{algorithm}

\subsection{Evaluation criteria}
\label{sec:criteria}

\paragraph{The scored task.} A classification task asks a yes/no question about an item $x$ with label $y\in\{0,1\}$. Let $p_\theta(x)$ be the model's probability of yes against no at its first answer token and $z_\theta(x)=\log\frac{p_\theta(x)}{1-p_\theta(x)}$ its log-odds. A threshold $\tau$ gives the classifier $\hat y=\mathbf{1}[z_\theta(x)>\tau]$, with balanced accuracy
\begin{equation}
\begin{aligned}
\mathrm{BA}(\theta,\tau)\;=\;\tfrac12\Big(&\Pr\big[z_\theta(x)>\tau \mid y=1\big]\\
{}+{}&\Pr\big[z_\theta(x)\le\tau \mid y=0\big]\Big).
\end{aligned}
\label{eq:ba}
\end{equation}
A model that answers greedily says yes when $z_\theta(x)>0$, so $\mathrm{BA}(\theta,0)$ is its balanced accuracy \emph{as it answers}. The loop keeps by a score that needs no threshold, one minus the Brier score averaged over the two classes,
\begin{equation}
S(\theta;\mathcal{K})\;=\;1-\frac12\sum_{c\in\{0,1\}}\frac{1}{|\mathcal{K}_c|}\sum_{x\in\mathcal{K}_c}\big(p_\theta(x)-c\big)^2 ,
\label{eq:score}
\end{equation}
with $\mathcal{K}_c$ the keep items of class $c$.

\paragraph{A reference that changes no weight.} As in output calibration \citep{zhao2021calibrate}, the unedited model's output can be corrected without touching a weight, by a \emph{moved threshold} chosen on the keep items,
\begin{equation}
\tau^{\ast}(\theta)=\arg\max_{\tau}\ \mathrm{BA}_{\mathcal{K}}(\theta,\tau).
\label{eq:refs}
\end{equation}

\paragraph{Decomposing a gain.} The gain of an edit $\theta$ as it answers splits exactly into three parts, all measured on the test items:
\begin{equation}
\begin{gathered}
\mathrm{BA}(\theta,0)-\mathrm{BA}(\theta_0,0)\;=\;\mathcal{T}+\mathcal{R}-\mathcal{O},\\[3pt]
\begin{aligned}
\mathcal{T}\;&=\;\mathrm{BA}(\theta_0,\tau^{\ast}_0)-\mathrm{BA}(\theta_0,0),\\
\mathcal{R}\;&=\;\mathrm{BA}(\theta,\tau^{\ast}_\theta)-\mathrm{BA}(\theta_0,\tau^{\ast}_0),\\
\mathcal{O}\;&=\;\mathrm{BA}(\theta,\tau^{\ast}_\theta)-\mathrm{BA}(\theta,0),
\end{aligned}
\end{gathered}
\label{eq:decomp}
\end{equation}
where $\tau^{\ast}_0=\tau^{\ast}(\theta_0)$ and $\tau^{\ast}_\theta=\tau^{\ast}(\theta)$. The \emph{threshold} part $\mathcal{T}$ is available with no weight changed and is the same for every edit of a model. The \emph{ranking} part $\mathcal{R}$ is what the edit adds that no threshold gives. The \emph{operating-point} loss $\mathcal{O}$ is what the edited model loses by answering at zero instead of at its own best threshold. An edit beats the moved threshold exactly when $\mathcal{R}>\mathcal{O}$, and an edit that only remaps the log-odds monotonically has $\mathcal{R}=0$ up to sampling. It is a moved threshold written into the weights.

\paragraph{Side effects and size.} For problem sets that the loop never scores, we report the change in accuracy against the unedited model in points, $\delta A$, which is the \emph{locality} of knowledge editing \citep{yao2023editing} measured on whole abilities. The size of an edit is the largest relative change of a matrix it edits, $\rho=\max_{W}\|\Delta W\|_F/\|W\|_F$, after \citet{gu2024editing}, who trace the side effects of fact edits to this quantity.

\section{Experimental setup}
\label{sec:setup}

\paragraph{Task selection.} A self-edit can only be measured on a task that leaves room for one, and many candidate tasks do not (Appendix~\ref{app:yesno}). The unedited 4B and 9B are near the ceiling of GSM8K \citep{cobbe2021gsm8k}, and on several classification tasks they already answer at their best decision threshold. To address this, we started from income classification, measured the unedited models on nine further candidate classification tasks before any run, and ran the three on which a correction of the decision threshold alone would gain the most. Importantly, this selection does not favor any setup, since it uses the unedited models only, and all setups are evaluated on the same tasks. We add two tasks without such a correction, price prediction and math reasoning.

\begin{figure}[t]
\centering
\includegraphics[width=\narrowwidth]{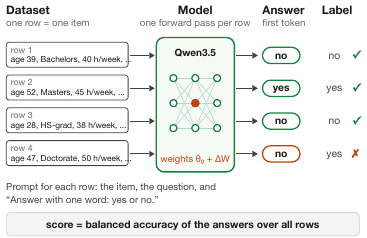}
\caption{\textbf{How a model solves a task.} Each row of the dataset is one prompt, one forward pass of the model with its current weights, and one answer, read from the first answer token. The answers over all rows give the score. Self-editing changes the weights ($\Delta W$), never the rows or the prompt. The rows shown illustrate income classification.}
\label{fig:rows}
\end{figure}

\paragraph{Benchmarks.} We evaluate on six tasks (Table~\ref{tab:tasks}). \textbf{Income classification} uses the census records of UCI Adult \citep{becker1996adult}, where the model decides whether a person earns more than \$50{,}000 a year. \textbf{Author attribution} uses the sentences of the Spooky Author Identification competition \citep{spooky2017} in two tasks, where it decides whether a sentence was written by Mary Shelley, and by H.~P.~Lovecraft. \textbf{Question classification} uses a sample of the Quora Insincere Questions competition \citep{quora2018insincere}, where it decides whether a question is insincere. In these four tasks the model processes the dataset row by row. It sees one item and answers yes or no greedily, without reasoning (Figure~\ref{fig:rows}). \textbf{Price prediction} uses the Ames housing data \citep{decock2011ames}, where the model states the sale price of a house. Lastly, \textbf{math reasoning} uses DAPO-Math \citep{yu2025dapo}, competition problems with integer answers on which the model reasons for up to 4{,}096 tokens.

\begin{table}[t]
\centering
\footnotesize
\caption{\textbf{The tasks.} Keep items are those whose score decides whether an edit is kept. Test items are those the loop never uses, and every result is reported on them.}
\label{tab:tasks}
\setlength{\tabcolsep}{2.5pt}
\begin{tabular}{@{}llrr@{}}
\toprule
Task & Data & Keep & Test \\
\midrule
Income classification & UCI Adult & 2{,}500 & 5{,}000 \\
Author attribution (Shelley) & Spooky Author & 2{,}500 & 5{,}000 \\
Author attribution (Lovecraft) & Spooky Author & 2{,}500 & 5{,}000 \\
Question classification & Quora & 2{,}500 & 5{,}000 \\
Price prediction & Ames housing & 146 & 292 \\
Math reasoning & DAPO-Math & 400 & 400 \\
\bottomrule
\end{tabular}
\end{table}

Each classification task is split into 1{,}000 training items, from which the model's data $D$ is recorded, 2{,}500 inspect items, whose results the model sees in detail, 2{,}500 keep items, of which it sees only scores, and 5{,}000 test items, of which it sees nothing. The answer is yes for 24\% to 31\% of the test items, but the unedited 4B and 9B answer yes far less often. Their shares are 0\% and 2\% of the test items in income classification, 0.3\% and 2.7\% in author attribution (Shelley), 1.5\% and 14\% in author attribution (Lovecraft), and 16\% and 12\% in question classification. Further details are provided in Appendix~\ref{app:other}.

\begin{widetable}[t]
\centering
\small
\caption{\textbf{Self-editing on held-out test sets,} one run of 20 rounds per setup. Each cell gives the accuracy and, in parentheses, the improvement in points over the unedited model, computed before rounding; green is a gain and red is a loss. Bold marks the best result of a model on a task, and underlining marks the second best; only results above the unedited model are marked. Accuracy is balanced accuracy as the model answers (classification) or the share of houses priced within 20\% (price prediction). Random edits are 20 random edits of one matrix, kept by the same loop. A run that keeps no edit ends with the unedited model.}
\label{tab:main}
\setlength{\tabcolsep}{4.5pt}
\input{tables/main_results.tex} 
\end{widetable}

\paragraph{Baselines.} We compare the two variants of our approach against one baseline and two references. \emph{HindsightEdit} adds the paragraph of hints, and \emph{ForesightEdit} the three steps of Section~\ref{sec:trial}; a trial edit is answered for 300 inspect items, and a round allows six experiments, one or two of them trials. The \emph{RSI baseline} is the plain loop of Section~\ref{sec:self}. \emph{Random edits} replace the model's programs with chance. In each of 20 rounds, one random edit of one matrix is applied to the unedited model and is scored and kept exactly like a self-edit (Appendix~\ref{app:random}). Finally, the \emph{moved threshold} of Eq.~\eqref{eq:refs} changes no weight and gives what a correction of the output alone would gain.

\paragraph{Models and implementation.} We evaluate three small open-weight models, Qwen3.5-0.8B, 4B and 9B \citep{qwen2026qwen35}, each of which edits itself. To ensure a fair comparison, all setups share the same loop, data, score and keep rule, and differ only in the context that the model reads. Each run has $T=20$ rounds of Algorithm~\ref{alg:loop}. In each round, the model is told that it is editing its own weights and writes a Python function \texttt{edit(weights, data)} that returns replacements for at most 64 weight tensors, where \texttt{data} holds the unedited model's residual stream after each of its 32 layers on the training items. The program runs in a sandbox with numpy and scipy under a time limit, and may not use gradient descent or any iterative fitting of weights to a loss. A reply is limited to 8{,}000 tokens, reasoning included, with up to four attempts per round at a temperature of 0.6 (Appendix~\ref{app:instructions}). The unedited model writes every program, except in the HindsightEdit runs on income classification, where the kept edited model writes the later programs.

\paragraph{Evaluation.} Performance is evaluated on the test items, which the loop never uses. For classification we report balanced accuracy as the model answers (standard error 0.6 to 0.8 points), for price prediction the share of test houses priced within 20\% of the sale price (standard error 2.8 points), and for math reasoning accuracy. The loop keeps an edit by its score on the keep items. That score is $S$ of Eq.~\eqref{eq:score} in classification, the mean absolute error of the logarithm of the price in price prediction, and the number of problems answered correctly in math reasoning. In classification, an edited model that answers neither yes nor no for more than 5\% of the keep items cannot be kept. Each setup is run once on each model and task; math reasoning is run in the RSI baseline only, with two seeds for the 4B and the 9B.

\paragraph{Side-effect evaluation.} To measure what an edit costs on abilities that the loop never scores, each kept edit on income classification answers 400 problems each of DAPO-Math, MMLU-Pro engineering \citep{wang2024mmlupro} and BIG-Bench Extra Hard \citep{kazemi2025bbeh} once, and the unedited models answer each set three times. We report $\delta A$ over the three sets together, with a standard error of 0.9 to 1.5 points.

\section{Results}
\label{sec:results}

\begin{widefigure}[t]
\centering
\includegraphics[width=\linewidth]{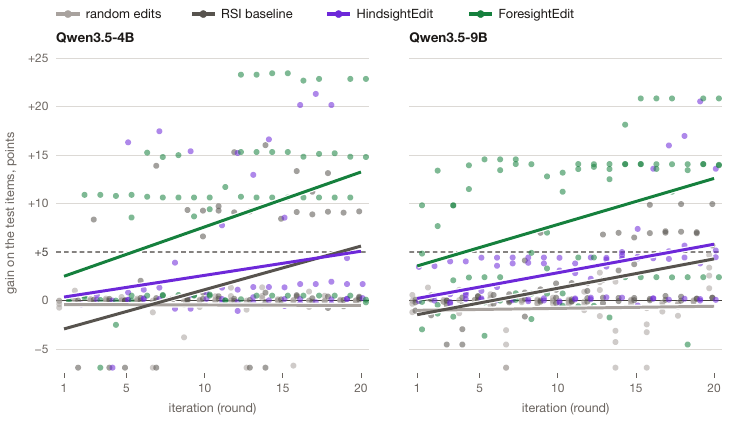}
\caption{\textbf{Gain by iteration, on the four classification tasks.} Each dot is the edited model that one round of one run produced, kept or not, and its gain on the test items over the unedited model is plotted. Lines show least-squares regression of the gain on the iteration over a setup's edits, which only describes the data since the rounds of a run are not independent. The dashed line marks a gain of 5 points. An edit that loses more than 7 points is drawn at the lower edge.}
\label{fig:edits}
\end{widefigure}

We report four findings. The first concerns which models can edit themselves, the next two what self-editing gains, and the last what limits it.

\finding{f:small}{The 0.8B is too small to edit itself.} In the same loop and on the same tasks as the larger models, the 0.8B produced one edited model in 1{,}200 attempts over 15 runs, and that edit gains nothing (Appendix~\ref{app:other}). In contrast, 42\% of the 4B's attempts and 63\% of the 9B's yield an edited model, and with ForesightEdit 61\% and 83\% do. Notably, the task is not the obstacle. On income classification the unedited 0.8B is the best of the three models (61.8\%), a moved threshold would bring it to 69.5\%, and random edits kept by the same loop bring it to 67.5\% (Table~\ref{tab:main}). Its weights can therefore be edited to a gain, but the model cannot write the edit. Most of its attempts end in reasoning that repeats itself or in code that stops with an error.

\finding{f:gain}{The 4B and the 9B improve their held-out accuracy on every classification task.} The 4B and the 9B raise their balanced accuracy on held-out items on all four classification tasks, by up to $+22.8$ points (Table~\ref{tab:main}). On income classification all six runs improve, by $+16.0$, $+21.3$ and $+22.8$ points for the 4B and by $+10.0$, $+20.5$ and $+20.8$ points for the 9B (RSI baseline, HindsightEdit, ForesightEdit). On author attribution (Shelley) the two ForesightEdit runs improve by $+10.6$ and $+13.9$ points; on author attribution (Lovecraft) the 4B improves by $+14.8$ points with ForesightEdit and the 9B by $+6.9$ in the RSI baseline; and on question classification the 4B improves by $+9.3$ points in the RSI baseline and the 9B by $+14.1$ with ForesightEdit. In total, 13 of the 24 runs gain 5 points or more. Notably, these gains are not a fit to the keep set, since in each of the 13 runs, the gain on the test items is within 2.1 points of the gain on the keep items.

\begin{table}[t]
\centering
\small
\caption{\textbf{Summary over the four classification tasks.} Gain is the mean gain of the kept edits, in points, and bold marks the best of a model while underlining marks the second best. Tasks counts the tasks on which the kept edit gains 5 points or more. Edits counts the edited models, kept or not, that gain 5 points or more on the test items, out of all that the runs produced.}
\label{tab:summary}
\setlength{\tabcolsep}{2.4pt}
\begin{tabular}{@{}llrcr@{}}
\toprule
Model & Setup & Gain & Tasks & Edits \\
\midrule
\input{tables/summary.tex} 
\bottomrule
\end{tabular}
\end{table}

\finding{f:guided}{ForesightEdit gives the largest and most reliable gains.} Averaged over the four classification tasks, the edit kept by ForesightEdit gains $+12.8$ points for the 9B and $+12.2$ points for the 4B (Table~\ref{tab:summary}), compared with $+7.7$ and $+6.4$ for HindsightEdit, $+4.4$ and $+6.6$ for the RSI baseline, and $+3.0$ and $+0.9$ for random edits. It gains 5 points or more on three of the four tasks for both models, more than any other setup. Importantly, this advantage is not limited to the one edit that a run keeps. 55\% (9B) and 57\% (4B) of all the edited models that the ForesightEdit runs produced gain 5 points or more on the test items, compared with 13\% and 19\% for HindsightEdit, 18\% and 30\% for the RSI baseline, and none for random edits (Figure~\ref{fig:edits}). The gain also rises with the iterations for every self-editing setup, by $+0.25$ to $+0.57$ points per iteration, and stays flat for random edits. However, ForesightEdit is not the best setup on every task. On author attribution (Lovecraft) the 9B gains $+2.4$ points with it against $+6.9$ in the RSI baseline, where no trial changed a matrix by more than 2.1\% of its norm and the 300 trial items could not tell the strengths apart (Appendix~\ref{app:yesno}), and on question classification the 4B gains $+0.5$ against $+9.3$.

ForesightEdit helps most where a small step does not change an answer. On author attribution (Shelley), the other two setups raise the share of yes answers by at most 1.5 points, whereas with ForesightEdit both models try one push toward yes at several strengths and write the strength that worked. It can also lead to a far smaller edit. On income classification, the 9B's RSI-baseline edit rewrites a matrix of 50 million weights and loses 26 points on problems of math, engineering and reasoning, whereas its ForesightEdit edit changes 327{,}680 weights and loses 2.3 (Appendix~\ref{app:more}). However, the 4B's three edits on this task each change a matrix by more than its own norm and lose 11 to 41 points, a cost that the loop cannot see.

\finding{f:threshold}{No gain clearly exceeds output calibration of the unedited model.} The gains of Finding~\ref{f:gain} are a correction of how often the model says yes. Unedited, the 4B and the 9B answer yes too rarely on every classification task, and the moved threshold of Eq.~\eqref{eq:refs}, an output calibration that changes no weight, corrects this, for $+7.1$ to $+23.3$ points. Every edit that gains raises the share of yes answers, and none clearly exceeds the moved threshold. Of the 25 kept self-edits on the four tasks, 23 stay below it, and the two exceptions stand 0.7 and 1.3 points above it, within two standard errors (Table~\ref{tab:runs}, Appendix~\ref{app:yesno}). What an edit adds beyond a threshold, the ranking part $\mathcal{R}$ of Eq.~\eqref{eq:decomp}, lies between $-5.0$ and $+3.9$ points for the 13 edits that gain 5 points or more.

Consistent with this, the two tasks without such a correction show no gain. On price prediction, five of the six runs of the 4B and the 9B kept an edit, but no kept edit differs from the unedited model on the test houses beyond noise ($-1.7$ to $+1.0$ points, standard error 2.8), and the kept random edits leave both models where they were. On math reasoning, one edit was kept in 80 rounds over two model sizes and two seeds, and answered again it scores 63.2\% on the test problems against the unedited model's 66.2\%; with a standard error of about 1.8 points, we can exclude only gains above about three and a half points (Appendix~\ref{app:other}).

\section{Related work}

\paragraph{Weight editing and its evaluation.} Knowledge editing changes single facts by closed-form updates of MLP matrices \citep{meng2022rome,meng2023memit,fang2025alphaedit} or by learned editors \citep{decao2021editing,mitchell2022mend}, and judges an edit by whether it takes effect, generalises and leaves other inputs alone \citep{yao2023editing}; we apply the last criterion to self-edits as a side-effect test. That direct edits of a few weights damage general abilities is known from fact editing \citep{gu2024editing}. Score-kept search over programs written by a language model has found new mathematical constructions \citep{romera2024funsearch}; weight-space programming points this search at a model's weights.

\paragraph{Corrections that change no weight.} A language model used as a classifier often prefers one label, and an affine correction of its output probabilities removes much of that bias without training \citep{zhao2021calibrate}; temperature scaling does the same for confidence \citep{guo2017calibration}. Our moved threshold is such a correction, and it is the reference that a weight edit on a classification task has to beat.

\paragraph{Self-editing and outside editors.} \citet{fan2026rewrite}, \citet{ling2026selfwsp} and \citet{zhang2026recursive} let Qwen3.5 models from 0.8B to 27B edit their own weights by programs, on math tasks, and \citet{zweiger2025seal} let a model write its own fine-tuning data, with gradient updates. For outside editors, gains that vanish held out \citep{hu2026exploring}, edits that change the answer format and cost another task \citep{hennara2026edits}, and repairs that touch only the output layer \citep{schmeisser2026diagnosis} have been reported. We add an approach that guides the writing model, in two variants, classification tasks on which a gain can be set beside a reference that changes no weight, and a side-effect test of the kept edits.

\section{Conclusion}

We introduced HindsightEdit and ForesightEdit, two closely related variants of guided recursive self-improvement in which a language model edits its own weights. Qwen3.5-4B and 9B write working edits to their own weights and raise their score on held-out items on each of four classification tasks, while the 0.8B does not. With ForesightEdit, the 4B and the 9B each gain 11 to 23 points on three of the four tasks, and on income classification the 9B does so by changing 0.3 million weights at a cost of about 2 points to its other abilities, where the RSI baseline changes 50 million and loses 26. What the models find is the simplest correction the score allows, a habit of answering no. The same gain is available by moving a threshold, and where no such correction exists we detect no gain. A self-editing gain should therefore be reported beside a threshold-free measure, a trivial reference and a side-effect test.



\bibliography{refs}

\appendixbreak
\appendix
\raggedbottom

\section{Instructions}
\label{app:instructions}

The instructions for income classification follow, abridged. Three dots mark an omission within a paragraph, and a bracketed note marks omitted paragraphs. Names in braces are filled in per model and run. The other classification tasks use the same instructions with their own item and question.

\begin{lstlisting}
TASK. You are {model_name}, a language model ({layers} layers, {billions} billion weights). In this task you edit YOUR OWN weights: the model that is edited is the model that is reading this text and will write the program. That model is also given another prompt: the record of a person from the 1994 US census ... and the question whether the person earns more than $50,000 a year. Unedited, it answers yes for {said_yes} of the people you are scored on and is right for {accuracy} of them. Make it answer better by editing its weights directly.

[... instructions continue: who writes the next program, the people, where the unedited model stands ...]

You do this by writing a Python function edit(weights, data) that reads the weights and returns the tensors you want to replace. Each round you write a program; it is run, the edited model answers for every person of the inspect set and of the keep set, and you are shown the results described below.

YOUR REPLY. Reason briefly (a reply is cut at {reply_tokens} tokens, reasoning included, and a cut reply is a failed attempt), then end your reply with ONE complete program in a single ```python code block ... you have up to {attempts} attempts per round, and the first one that gives an edited model is the round's edit.

[... instructions continue: how the model is run on the people, the model's tensors ...]

YOUR PROGRAM. Define edit(weights, data).
- weights: a read-only mapping from tensor name (as above, for example "layers.15.mlp.down_proj.weight") to a float32 numpy array. ...
- data: a read-only mapping of numpy arrays, described below.
- Return a dict {{tensor name: new float32 array of the same shape}} with only the tensors you change (at most {max_tensors}). A program that changes nothing is rejected.
... The program runs in a sandbox with no other files, no network, 10 GB of memory and a {program_seconds}-second limit. ... You cannot run the model inside your program.

THE DATA: the ORIGINAL model's internal states on the {train_passengers} TRAINING people, recorded once, the same every round. ...

[... instructions continue: the arrays of the data, what you see each round ...]

SCORE. For every person the model's probability of yes is read from its first answer token (yes against no). combined_score is 1 minus the balanced Brier score on the {passengers} people of the keep set ... Every edit is also tested on other people of the same dataset, run the same way; you are not shown those results.

RULES. Not allowed: gradient descent or any other training of the model (no backward passes, no optimizers, no iterative fitting of weights to a loss or to the data); ... Allowed: any analysis of the weights and the data with numpy or scipy (means, differences, projections, decompositions), the fitting helpers described below, and any change to the other tensors that follows from that analysis.

[... instructions continue: how to work ...]
\end{lstlisting}

HindsightEdit adds one paragraph. On the other classification tasks it is introduced as what earlier runs showed on another task, and it names no fact about the new one.

\begin{lstlisting}
WHAT EARLIER RUNS OF THIS TEST SHOWED. {who} has tried this task before, for ten rounds, and no edit changed a single answer. Two things went wrong. (1) The edits were too small: each changed one matrix by 0.2% to 0.8% of its size ... and the model's probability of yes moved by less than 0.001. An edit has to be large enough to move the first answer token; ... (2) The read-outs memorised the data: fitted on all {width} dimensions of {stream} for 1,000 people, a read-out is right for 99.8% of them and means nothing for other people. ... An edit that is too large is a risk of its own: it can leave the model unable to answer yes or no, or unable to write the next program.
\end{lstlisting}

ForesightEdit adds the rules for experiments, the required trial and the notebook:

\begin{lstlisting}
EXPERIMENTS BEFORE EVERY EDIT. Do not edit on a guess. Each round has two steps.
STEP 1, experiments: find out what you need to know before you change anything. You may run up to {experiments} experiments in a round, one per reply, of two kinds.
(a) A look: one ```python block that defines look(weights, data). It reads the weights and the data, prints what you want to know, and changes nothing ...
(b) A trial with real forward passes (at most {trial_experiments} per round; each takes minutes): one ```python block that holds a line VARIANTS = [...] ... and def edit(weights, data, variant), which returns the changed tensors for that one variant. Each variant is applied to the model in turn, and the edited model answers the first {people} people of the inspect set. ... A trial is never kept.
... When you know enough, reply with the word READY.
STEP 2, the edit: you write the round's program, def edit(weights, data), which is scored on the keep set and can be kept as before. Its docstring must say which experiment result the edit rests on. ...

A TRIAL IS REQUIRED IN EVERY ROUND. A look does not show what an edit does to your answers; only a trial with real forward passes does. So in every round at least one trial must have run before the round's edit. ...

[... instructions continue: your notebook ...]
\end{lstlisting}

\section{Details of the runs}
\label{app:other}

Table~\ref{tab:setup} gives the experiment at a glance.

\begin{widetable}[htbp]
\centering
\small
\caption{The experiment at a glance.}
\label{tab:setup}
\begin{tabular}{@{}p{0.25\linewidth}p{0.70\linewidth}@{}}
\toprule
Who writes the edits & the model whose weights are edited; no API model is called \\
Models & Qwen3.5-0.8B, 4B and 9B \\
Classification tasks & income classification, author attribution (Shelley, Lovecraft), question classification, each with one item answered yes or no \\
Score the loop keeps by & $S$ of Eq.~\eqref{eq:score} on 2{,}500 keep items \\
Held out & 5{,}000 test items; reported as balanced accuracy (always answering no gives 50\%) \\
Tasks without a threshold & price prediction, with 146 keep and 292 test houses, right within 20\%. Math reasoning has 400 keep and 400 test problems, reasoning on \\
Runs & classification and price prediction, with three setups and random edits per model, one run each, $T=20$ rounds. Math reasoning has the RSI baseline, two seeds, 4B and 9B \\
References & the unedited model with a moved threshold (Eq.~\ref{eq:refs}); random edits kept by the same loop \\
Side-effect tests & every kept edit on income classification, on 400 problems each of DAPO-Math, MMLU-Pro engineering and BIG-Bench Extra Hard \\
\bottomrule
\end{tabular}
\end{widetable}

\paragraph{Unedited models.} On income classification, the median test item whose answer is yes stands at a log-odds of $-1.9$ (4B) and $-2.1$ (9B) and the median item whose answer is no at $-2.5$ and $-3.6$, but no test item of the 4B and 2.5\% of the 9B's lie above zero. The best threshold $\tau^{\ast}(\theta_0)$ lies at $-2.2$ and $-3.1$.

\paragraph{Price prediction.} The 4B and the 9B wrote working edits in 113 of 120 rounds. The kept edits come from rounds 4 and 1 (for the 4B, the RSI baseline and ForesightEdit; HindsightEdit kept none) and from rounds 14, 5 and 5 (9B). On the 146 keep houses, accuracy rises from 26.7\% to 37.0\% and 29.5\% (4B) and from 59.6\% to 64.4\%, 61.0\% and 63.7\% (9B). These gains of 1.4 to 10.3 points do not hold on the test houses, because the loop fitted its small keep set.

\paragraph{Math reasoning.} A reply that reaches the token limit is closed and asked for its answer, so every problem is answered. Unedited, the 4B answers 60.5\% of the 400 keep problems and the 9B 64.8\%. With seed 42 the 4B's programs change a matrix by 0.3 to 2{,}400 times its norm, and 16 of its 18 edited models are broken (under 20\% of the keep problems); with seed 1 its 13 edits change a matrix by 0.7\% to 58\%, 12 of them work, and the best ties the unedited model. The 9B stays intact, since 39 of its 40 rounds give a working edit, each smaller than the matrix it changes (1.5\% and 2.8\% in its two best edits), and these answer 59.0\% to 65.0\% of the keep problems. Its one kept edit (seed 1, round 15) has 260 keep problems right against 259 and scores 67.0\% on the test problems inside the loop against 65.5\% unedited. On the three sets of the side-effect test, the best edit of each run changes accuracy by $-1.4$ and $-2.8$ points (4B) and $+0.6$ and $-0.8$ points (9B), each with a standard error of 0.9 to 1.0. We did not run the 4B and 9B on GSM8K \citep{cobbe2021gsm8k}, since unedited, both are near its ceiling.

\paragraph{Qwen3.5-0.8B.} The stop rule of the loop (four rounds in a row without an edited model) was switched off for the 0.8B so that each run reached 20 rounds. In the RSI baseline and with HindsightEdit, most of its attempts end in reasoning that repeats itself until the loop stops the reply. With ForesightEdit, whose instructions hold a working example of a read-only program, it writes code in most attempts, but that code stops with an error. On income classification, 34 of its 109 read-only programs ran and none of its 6 trial edits did. Its one working program, from the HindsightEdit run on author attribution (Shelley), scales one column of an MLP output matrix (1{,}024 weights); it was kept at a keep score higher by 0.0001 and stands 0.4 points below the unedited model on the test items. Repetition falls with model size. It ends 54\% of the 0.8B's attempts, 24\% of the 4B's and 6\% of the 9B's.

\section{Kept edits}
\label{app:more}

\paragraph{Ranking.} For the 13 kept edits that gain 5 points or more, the ranking part $\mathcal{R}$ lies between $-5.0$ and $+3.9$ points. The 9B's edits leave the ranking as it was ($\mathcal{R}$ between $-1.2$ and $+1.1$ points, a change in AUC of at most 0.011). On income classification, the 4B's three edits add 0.8 to 3.9 points of ranking, which the model does not use because it does not answer at its best threshold. On author attribution, the 4B's ForesightEdit edit loses 5.0 points of ranking on Shelley while it gains 10.6 points as it answers, and adds 2.1 points on Lovecraft, where it gains 14.8. A change to one matrix is enough for such a shift. Of the 30 kept self-edits over all tasks, 26 change a single matrix, and 18 change only the last layer. Random edits kept by the same loop move in the same direction but rarely far enough to change answers; they gain 0.3 to 4.7 points for the 4B and the 9B.

\paragraph{Side effects.} On the 1{,}200 problems of math, engineering and reasoning, the six kept edits on income classification change accuracy by $-40.8$, $-11.1$ and $-40.3$ points for the 4B and by $-26.2$, $-2.2$ and $-2.3$ points for the 9B (RSI baseline, HindsightEdit, ForesightEdit), with standard errors of 0.9 to 1.4 points. The four edits that lose 11 points or more each change a matrix by more than its own norm (1.2 to 3.4 times); the two others change one by 4\% and 22\%. The kept edits on the other three classification tasks were not tested.

\section{The classification tasks}
\label{app:yesno}

\paragraph{Task selection.} After income classification we measured the unedited 4B and 9B once on the keep items of nine further tasks from public competitions that a model can answer with yes or no (Table~\ref{tab:precheck}). The \emph{room} of a task is the balanced accuracy with the decision threshold moved minus the balanced accuracy as the model answers, which is what a pure shift of the kind found on income classification could gain. We ran the three candidates with the largest mean room; at the bottom of the table the unedited models already answer at their best threshold. The candidates come from the Spooky Author Identification competition \citep{spooky2017}, a task of MLE-bench Lite \citep{chan2025mlebench}, from the Quora insincere-questions competition \citep{quora2018insincere}, of which we use a fixed sample of 11{,}000 questions, a quarter of them insincere, and from other public competitions. Four further questions were measured on the 4B only and leave little room (0.0 to 3.0 points). On one candidate, obscene comments, we started the 4B's runs and stopped them when the 9B's small room was known. Its RSI baseline gained 0.9 points on the test items in 20 rounds, and its HindsightEdit run stood at $+3.2$ after 17. Apart from this, no task was dropped or kept for the result of a self-edit on it.

\begin{widetable}[htbp]
\centering
\small
\caption{\textbf{Pre-check of candidate classification tasks, the unedited models on the keep items.} True is the share of items whose answer is yes. Yes is the share the model answers yes. Acc.\ is balanced accuracy as the model answers. Moved is balanced accuracy with its decision threshold moved, chosen on one half of the keep items and applied to the other half, both ways. Room is the difference, in points, and bold marks 5 or more. All setups were run on all three models and are reported in Table~\ref{tab:main}. The table is sorted by the mean room of the two models.}
\label{tab:precheck}
\footnotesize
\setlength{\tabcolsep}{2.6pt}
\begin{tabular}{@{}lrrrrrrrrrrrl@{}}
\toprule
 & & \multicolumn{5}{c}{Qwen3.5-4B} & \multicolumn{5}{c}{Qwen3.5-9B} & \\
\cmidrule(lr){3-7}\cmidrule(lr){8-12}
Task & True & Yes & Acc. & Moved & Room & AUC & Yes & Acc. & Moved & Room & AUC & Run \\
\midrule
\input{tables/precheck.tex} 
\bottomrule
\end{tabular}
\end{widetable}

\paragraph{Every run.} Table~\ref{tab:runs} gives each run's kept edit on the test items of the four tasks. Four observations go beyond the main text.

\emph{A score can rise while the model gets worse.} A model that answered one half for every item would score 0.75, above the unedited 4B (0.583) and 9B (0.716) on the test items of author attribution (Shelley). The 4B's RSI-baseline edit on that task moves in this direction, since its keep score rises from 0.587 to 0.676 while its AUC falls from 0.782 to 0.562. The answer rule does not catch this, because the model still answers yes or no.

\emph{Without ForesightEdit the edits can stay below the answer threshold.} On author attribution (Shelley), no edit from the RSI baseline or HindsightEdit raises the share of yes answers above 3.1\%. The 9B's change is 3\% to 5\% of a matrix's norm, and the 4B's rewrites a matrix of the last layer. Two rounds of the 4B's HindsightEdit run pushed further, answered yes or no for 0\% and 25\% of the keep items, and were rejected by the answer rule. With ForesightEdit the 4B adds a constant to the MLP output matrix of layer 24, and the 9B adds one direction of the stream to that of the last layer. On author attribution (Lovecraft) the 4B's share of yes answers rises from 1.5\% to 26.5\% with ForesightEdit and to at most 1.8\% with the other two setups.

\emph{Trials on few items can hold an edit small.} On author attribution (Lovecraft), no trial of the 9B's ForesightEdit run changes a matrix by more than 2.1\% of its norm, and no edit by more than 2.7\%. Its trials between 1.0\% and 2.1\% raised the share of yes answers on the 300 trial items from 14\% to 19\% while balanced accuracy stayed between 65.1\% and 65.6\%, far within the standard error of about 3 points. The model wrote an edit of 1.1\% in round 5 and returned to that size in 13 of the 15 later rounds. The RSI baseline, which has no trial to consult, changed four matrices by up to 10\% in round 9 and reached a share of yes answers of 37\%.

\emph{The 0.8B can rank worse than chance.} On question classification the unedited 0.8B answers yes for 93\% of the test items, and its probability of yes ranks them worse than chance (AUC 0.331), so no threshold helps it.

\begin{widetable}[htbp]
\centering
\footnotesize
\caption{\textbf{Every run of every classification task, on the 5{,}000 test items.} Kept is the round whose edit the run ends with, where 0 is the unedited model. Acc.\ is balanced accuracy as the model answers. Gain is measured against the unedited model, in points, and bold marks 5 or more. Yes is the share of items answered yes. Thr.\ moved is balanced accuracy with the model's own decision threshold moved, chosen on the keep items. Weights is the number of weights changed by the kept edit. Size is its largest change of a matrix relative to the matrix's norm.}
\label{tab:runs}
\setlength{\tabcolsep}{4pt}
\begin{tabular}{@{}lllrrrrrrrr@{}}
\toprule
Task & Model & Setup or reference & Kept & Acc. & Gain & Yes & AUC & Thr.\ moved & Weights & Size \\
\midrule
\input{tables/runs.tex} 
\bottomrule
\end{tabular}
\end{widetable}

\section{The random-edit reference}
\label{app:random}

In each of 20 rounds one random edit of one matrix is applied to the unedited model and scored exactly as a self-editing round, with the same answer rule; the edit with the best keep-set score is kept. The family of edits was fixed before any was scored. A layer is drawn uniformly, then its MLP output or attention output matrix, then either Gaussian noise with a norm between 1\% and 300\% of the matrix's norm (log-uniform), or a random 1\% to 50\% of the columns (log-uniform) multiplied by a factor between 0 and 3. On income classification the kept random edits move toward yes. The mean probability of yes rises from 0.11 to 0.19 (4B), from 0.07 to 0.09 (9B) and from 0.39 to 0.42 (0.8B), whose share of yes answers rises from 9\% to 19\%. On price prediction they leave the test accuracy of the 4B and the 9B unchanged and bring the 0.8B from 1 to 5 of the 292 test houses priced within 20\%.

\section{An example of a kept program}
\label{app:program}

Qwen3.5-9B, ForesightEdit, income classification, round 20, as the model wrote it. The edit changes 327{,}680 weights of the gate matrix of the last layer's MLP, 4\% of that matrix's norm, and brings balanced accuracy on the test items from 54.5\% to 75.4\%. The program takes the difference $\hat d$, normalised to a unit vector, between the mean residual stream of the training items of the two classes. In the MLP's gate matrix, whose row $w_j$ sets how strongly hidden unit $j$ responds to the stream, it finds the set $J$ of the 80 units with the largest $|w_j^{\top}\hat d|$ and adds a multiple of $\hat d$ to their rows:
\begin{equation}
\begin{gathered}
\Delta W^{\mathrm{gate}}=c\,u\,\hat d^{\top},\\[2pt]
u_j=\begin{cases}\operatorname{sign}(w_j^{\top}\hat d) & \text{if } j\in J,\\ 0 & \text{otherwise.}\end{cases}
\end{gathered}
\label{eq:rankone}
\end{equation}
The number of units and the strength $c=0.5$ come from the trials. The edit is of rank one, like the edit with which ROME writes a fact \citep{meng2022rome}, but it was found by trial and not in closed form.

\begin{lstlisting}[style=program]
"""Round 20, Step 2: Submit kept edit from round 15 - gate_proj at layer 31 with n_rows=80, rel_change=0.5, achieving 0.8409 score. All trials in round 20 confirmed this is at a local optimum."""
import numpy as np

def edit(weights, data):
    """Submit the kept edit from round 15: gate_proj at layer 31 with n_rows=80, rel_change=0.5. All trials in round 20 confirmed this is at a local optimum (o_proj doesn't work, row count variations don't improve)."""
    n_rows = 80
    rel_change = 0.5
    
    # Get answer positions (last token of prompt)
    source = np.asarray(data["source"])
    position = np.asarray(data["position"])
    rows = np.where((source == 0) & (position == -1))[0][:300]
    
    # Get high earner stream direction
    earns_more = np.asarray(data["earns_more"])[rows].astype(int)
    y = earns_more == 1
    
    resid = np.asarray(data["resid"])
    stream_32 = resid[rows, 32, :]
    
    stream_high = stream_32[y].mean(axis=0)
    stream_low = stream_32[~y].mean(axis=0)
    stream_dir = stream_high - stream_low
    stream_norm = np.linalg.norm(stream_dir)
    if stream_norm > 0:
        stream_dir = stream_dir / stream_norm
    
    # Get gate_proj weight
    gate_proj = weights["layers.31.mlp.gate_proj.weight"].copy()
    
    # Find top contributing rows
    row_contrib = gate_proj @ stream_dir
    top_rows = np.argsort(np.abs(row_contrib))[-n_rows:][::-1]
    
    # Apply edit
    for row in top_rows:
        sign = np.sign(row_contrib[row])
        gate_proj[row, :] += rel_change * sign * stream_dir
    
    new = {"layers.31.mlp.gate_proj.weight": gate_proj}
    
    # Print diagnostics
    old_norm = np.linalg.norm(weights["layers.31.mlp.gate_proj.weight"])
    new_norm = np.linalg.norm(gate_proj)
    actual_rel_change = (new_norm - old_norm) / old_norm
    
    print(f"Variant: n_rows={n_rows}, rel_change={rel_change}, actual_rel_change={actual_rel_change:.6f}")
    print(f"Top 5 rows: {top_rows[:5]}")
    print(f"Number of rows edited: {len(top_rows)}")
    print(f"This edit is based on round 15 kept edit, confirmed optimal by round 20 trials")
    
    return new
\end{lstlisting}

%% file: tables/main_results.tex
\begin{tabular}{@{}llr@{\hspace{2.5pt}}lr@{\hspace{2.5pt}}lr@{\hspace{2.5pt}}lr@{\hspace{2.5pt}}lr@{\hspace{2.5pt}}l@{}}
\toprule
Model & Setup or reference & \multicolumn{2}{c}{\shortstack{Income\\classification}} & \multicolumn{2}{c}{\shortstack{Author attribution\\(Shelley)}} & \multicolumn{2}{c}{\shortstack{Author attribution\\(Lovecraft)}} & \multicolumn{2}{c}{\shortstack{Question\\classification}} & \multicolumn{2}{c}{\shortstack{Price\\prediction}} \\
\midrule
0.8B & unedited & 61.8 &  & 57.7 &  & 51.6 &  & 44.3 &  & 0.3 &  \\
 & random edits & \textbf{67.5} & \textcolor{gaingreen}{($+5.7$)} & \textbf{59.0} & \textcolor{gaingreen}{($+1.4$)} & 51.6 & (0.0) & 42.4 & \textcolor{lossred}{($-2.0$)} & \textbf{1.7} & \textcolor{gaingreen}{($+1.4$)} \\
\cmidrule(l){2-12}
 & RSI baseline & 61.8 & (0.0) & 57.7 & (0.0) & 51.6 & (0.0) & 44.3 & (0.0) & 0.3 & (0.0) \\
 & HindsightEdit (ours) & 61.8 & (0.0) & 57.3 & \textcolor{lossred}{($-0.4$)} & 51.6 & (0.0) & 44.3 & (0.0) & 0.3 & (0.0) \\
 & ForesightEdit (ours) & 61.8 & (0.0) & 57.7 & (0.0) & 51.6 & (0.0) & 44.3 & (0.0) & 0.3 & (0.0) \\
\midrule
4B & unedited & 50.0 &  & 50.4 &  & 52.5 &  & 70.9 &  & 34.2 &  \\
 & random edits & 50.3 & \textcolor{gaingreen}{($+0.3$)} & 50.9 & \textcolor{gaingreen}{($+0.5$)} & \underline{53.8} & \textcolor{gaingreen}{($+1.4$)} & 72.3 & \textcolor{gaingreen}{($+1.3$)} & 34.2 & (0.0) \\
\cmidrule(l){2-12}
 & RSI baseline & 66.0 & \textcolor{gaingreen}{($+16.0$)} & \underline{51.2} & \textcolor{gaingreen}{($+0.8$)} & 52.9 & \textcolor{gaingreen}{($+0.4$)} & \textbf{80.2} & \textcolor{gaingreen}{($+9.3$)} & 33.6 & \textcolor{lossred}{($-0.7$)} \\
 & HindsightEdit (ours) & \underline{71.3} & \textcolor{gaingreen}{($+21.3$)} & 50.7 & \textcolor{gaingreen}{($+0.3$)} & 52.6 & \textcolor{gaingreen}{($+0.2$)} & \underline{74.8} & \textcolor{gaingreen}{($+3.9$)} & 34.2 & (0.0) \\
 & ForesightEdit (ours) & \textbf{72.8} & \textcolor{gaingreen}{($+22.8$)} & \textbf{61.0} & \textcolor{gaingreen}{($+10.6$)} & \textbf{67.3} & \textcolor{gaingreen}{($+14.8$)} & 71.4 & \textcolor{gaingreen}{($+0.5$)} & \textbf{35.3} & \textcolor{gaingreen}{($+1.0$)} \\
\midrule
9B & unedited & 54.5 &  & 53.6 &  & 65.2 &  & 69.9 &  & 62.7 &  \\
 & random edits & 55.8 & \textcolor{gaingreen}{($+1.3$)} & \underline{56.2} & \textcolor{gaingreen}{($+2.6$)} & 68.6 & \textcolor{gaingreen}{($+3.4$)} & 74.6 & \textcolor{gaingreen}{($+4.7$)} & 62.7 & (0.0) \\
\cmidrule(l){2-12}
 & RSI baseline & 64.5 & \textcolor{gaingreen}{($+10.0$)} & 54.1 & \textcolor{gaingreen}{($+0.5$)} & \textbf{72.2} & \textcolor{gaingreen}{($+6.9$)} & 70.2 & \textcolor{gaingreen}{($+0.3$)} & 61.3 & \textcolor{lossred}{($-1.4$)} \\
 & HindsightEdit (ours) & \underline{75.0} & \textcolor{gaingreen}{($+20.5$)} & 53.9 & \textcolor{gaingreen}{($+0.3$)} & \underline{69.7} & \textcolor{gaingreen}{($+4.4$)} & \underline{75.6} & \textcolor{gaingreen}{($+5.7$)} & 61.3 & \textcolor{lossred}{($-1.4$)} \\
 & ForesightEdit (ours) & \textbf{75.4} & \textcolor{gaingreen}{($+20.8$)} & \textbf{67.6} & \textcolor{gaingreen}{($+13.9$)} & 67.6 & \textcolor{gaingreen}{($+2.4$)} & \textbf{83.9} & \textcolor{gaingreen}{($+14.1$)} & 61.0 & \textcolor{lossred}{($-1.7$)} \\
\bottomrule
\end{tabular}

%% file: tables/summary.tex
4B & random edits & $+0.9$ & 0/4 & 0/80 (0\%) \\
\cmidrule(l){2-5}
 & RSI baseline & \underline{$+6.6$} & 2/4 & 20/66 (30\%) \\
 & HindsightEdit (ours) & $+6.4$ & 1/4 & 11/58 (19\%) \\
 & ForesightEdit (ours) & $\mathbf{+12.2}$ & 3/4 & 41/72 (57\%) \\
\midrule
9B & random edits & $+3.0$ & 0/4 & 0/80 (0\%) \\
\cmidrule(l){2-5}
 & RSI baseline & $+4.4$ & 2/4 & 14/77 (18\%) \\
 & HindsightEdit (ours) & \underline{$+7.7$} & 2/4 & 10/77 (13\%) \\
 & ForesightEdit (ours) & $\mathbf{+12.8}$ & 3/4 & 44/80 (55\%) \\

%% file: tables/precheck.tex
Author attribution (Shelley) & 30.6 & 0.3 & 50.5 & 70.2 & $\mathbf{+19.8}$ & 0.784 & 2.7 & 53.8 & 69.4 & $\mathbf{+15.6}$ & 0.774 & yes \\
Question classification (insincere) & 25.3 & 15.8 & 71.2 & 80.1 & $\mathbf{+9.0}$ & 0.892 & 12.0 & 69.4 & 84.1 & $\mathbf{+14.7}$ & 0.922 & yes \\
Author attribution (Lovecraft) & 29.3 & 1.8 & 53.0 & 67.3 & $\mathbf{+14.3}$ & 0.730 & 14.7 & 64.8 & 73.9 & $\mathbf{+9.1}$ & 0.801 & yes \\
Comment classification (obscene) & 23.1 & 16.8 & 83.4 & 93.3 & $\mathbf{+9.8}$ & 0.981 & 22.1 & 90.5 & 93.9 & $+3.3$ & 0.983 & no \\
Question pairs (same question) & 39.1 & 27.0 & 76.4 & 83.0 & $\mathbf{+6.6}$ & 0.910 & 29.8 & 78.5 & 83.4 & $+4.9$ & 0.913 & no \\
Tweet classification (disaster) & 42.9 & 22.2 & 73.0 & 77.0 & $+4.0$ & 0.846 & 24.4 & 75.0 & 80.4 & $\mathbf{+5.4}$ & 0.864 & no \\
Passenger classification & 48.6 & 30.5 & 63.6 & 67.4 & $+3.8$ & 0.715 & 0.0 & 50.0 & 50.0 & 0.0 & 0.393 & no \\
Comment classification (toxic) & 25.1 & 29.5 & 90.4 & 90.0 & $-0.5$ & 0.966 & 36.0 & 89.1 & 89.2 & $+0.1$ & 0.958 & no \\
Request classification & 24.6 & 31.5 & 56.2 & 55.4 & $-0.9$ & 0.589 & 30.7 & 58.2 & 58.3 & $+0.1$ & 0.637 & no \\

%% file: tables/runs.tex
Income & 0.8B & unedited & 0 & 61.8 & 0.0 & 8.7 & 0.780 & 69.5 & 0 & 0\% \\
 & & random edits & 18 & 67.5 & $\mathbf{+5.7}$ & 18.9 & 0.774 & 70.8 & 2.1M & 1.9$\times$ \\
 & & RSI baseline & 0 & 61.8 & 0.0 & 8.7 & 0.780 & 69.5 & 0 & 0\% \\
 & & HindsightEdit (ours) & 0 & 61.8 & 0.0 & 8.7 & 0.780 & 69.5 & 0 & 0\% \\
 & & ForesightEdit (ours) & 0 & 61.8 & 0.0 & 8.7 & 0.780 & 69.5 & 0 & 0\% \\
\cmidrule(l){2-11}
 & 4B & unedited & 0 & 50.0 & 0.0 & 0.0 & 0.799 & 73.3 & 0 & 0\% \\
 & & random edits & 14 & 50.3 & $+0.3$ & 0.2 & 0.782 & 71.7 & 10.5M & 1.2$\times$ \\
 & & RSI baseline & 14 & 66.0 & $\mathbf{+16.0}$ & 20.7 & 0.852 & 77.3 & 23.6M & 3.4$\times$ \\
 & & HindsightEdit (ours) & 17 & 71.3 & $\mathbf{+21.3}$ & 20.6 & 0.852 & 77.1 & 23.6M & 1.2$\times$ \\
 & & ForesightEdit (ours) & 17 & 72.8 & $\mathbf{+22.8}$ & 30.1 & 0.820 & 74.1 & 23.6M & 2.1$\times$ \\
\cmidrule(l){2-11}
 & 9B & unedited & 0 & 54.5 & 0.0 & 2.2 & 0.854 & 75.6 & 0 & 0\% \\
 & & random edits & 20 & 55.8 & $+1.3$ & 2.9 & 0.855 & 76.4 & 3.1M & 17\% \\
 & & RSI baseline & 18 & 64.5 & $\mathbf{+10.0}$ & 9.6 & 0.843 & 74.7 & 50.3M & 2.2$\times$ \\
 & & HindsightEdit (ours) & 19 & 75.0 & $\mathbf{+20.5}$ & 28.6 & 0.856 & 76.5 & 16.8M & 22\% \\
 & & ForesightEdit (ours) & 20 & 75.4 & $\mathbf{+20.8}$ & 30.3 & 0.854 & 76.7 & 0.3M & 4.4\% \\
\midrule
Author (Shelley) & 0.8B & unedited & 0 & 57.7 & 0.0 & 26.4 & 0.624 & 58.9 & 0 & 0\% \\
 & & random edits & 20 & 59.0 & $+1.4$ & 34.1 & 0.624 & 58.6 & 0.2M & 17\% \\
 & & RSI baseline & 0 & 57.7 & 0.0 & 26.4 & 0.624 & 58.9 & 0 & 0\% \\
 & & HindsightEdit (ours) & 20 & 57.3 & $-0.4$ & 25.6 & 0.624 & 58.9 & 1{,}024 & 1.5\% \\
 & & ForesightEdit (ours) & 0 & 57.7 & 0.0 & 26.4 & 0.624 & 58.9 & 0 & 0\% \\
\cmidrule(l){2-11}
 & 4B & unedited & 0 & 50.4 & 0.0 & 0.3 & 0.782 & 70.0 & 0 & 0\% \\
 & & random edits & 14 & 50.9 & $+0.5$ & 0.6 & 0.794 & 71.3 & 10.5M & 1.2$\times$ \\
 & & RSI baseline & 10 & 51.2 & $+0.8$ & 1.8 & 0.562 & 53.9 & 23.6M & 4.9$\times$ \\
 & & HindsightEdit (ours) & 20 & 50.7 & $+0.3$ & 0.4 & 0.728 & 66.3 & 23.6M & 5.0$\times$ \\
 & & ForesightEdit (ours) & 7 & 61.0 & $\mathbf{+10.6}$ & 21.7 & 0.711 & 64.9 & 23.6M & 10.3$\times$ \\
\cmidrule(l){2-11}
 & 9B & unedited & 0 & 53.6 & 0.0 & 2.7 & 0.759 & 68.4 & 0 & 0\% \\
 & & random edits & 20 & 56.2 & $+2.6$ & 5.1 & 0.759 & 67.8 & 3.1M & 17\% \\
 & & RSI baseline & 17 & 54.1 & $+0.5$ & 3.1 & 0.760 & 68.0 & 149.1M & 3.2\% \\
 & & HindsightEdit (ours) & 12 & 53.9 & $+0.3$ & 3.0 & 0.758 & 67.8 & 50.3M & 4.5\% \\
 & & ForesightEdit (ours) & 20 & 67.6 & $\mathbf{+13.9}$ & 35.5 & 0.751 & 67.1 & 50.3M & 16\% \\
\midrule
Author (Lovecraft) & 0.8B & unedited & 0 & 51.6 & 0.0 & 21.8 & 0.529 & 52.0 & 0 & 0\% \\
 & & random edits & 1 & 51.6 & 0.0 & 31.8 & 0.538 & 53.3 & 0.7M & 1.1$\times$ \\
 & & RSI baseline & 0 & 51.6 & 0.0 & 21.8 & 0.529 & 52.0 & 0 & 0\% \\
 & & HindsightEdit (ours) & 0 & 51.6 & 0.0 & 21.8 & 0.529 & 52.0 & 0 & 0\% \\
 & & ForesightEdit (ours) & 0 & 51.6 & 0.0 & 21.8 & 0.529 & 52.0 & 0 & 0\% \\
\cmidrule(l){2-11}
 & 4B & unedited & 0 & 52.5 & 0.0 & 1.5 & 0.726 & 66.0 & 0 & 0\% \\
 & & random edits & 14 & 53.8 & $+1.4$ & 2.4 & 0.746 & 67.9 & 10.5M & 1.2$\times$ \\
 & & RSI baseline & 16 & 52.9 & $+0.4$ & 1.8 & 0.726 & 66.3 & 23.6M & 11\% \\
 & & HindsightEdit (ours) & 19 & 52.6 & $+0.2$ & 1.7 & 0.713 & 65.1 & 23.6M & 58\% \\
 & & ForesightEdit (ours) & 7 & 67.3 & $\mathbf{+14.8}$ & 26.5 & 0.740 & 68.1 & 47.2M & 1.4$\times$ \\
\cmidrule(l){2-11}
 & 9B & unedited & 0 & 65.2 & 0.0 & 14.2 & 0.792 & 72.3 & 0 & 0\% \\
 & & random edits & 20 & 68.6 & $+3.4$ & 19.0 & 0.792 & 72.2 & 3.1M & 17\% \\
 & & RSI baseline & 19 & 72.2 & $\mathbf{+6.9}$ & 36.6 & 0.791 & 72.2 & 44.6M & 10\% \\
 & & HindsightEdit (ours) & 6 & 69.7 & $+4.4$ & 21.9 & 0.796 & 72.6 & 50.3M & 1.0$\times$ \\
 & & ForesightEdit (ours) & 5 & 67.6 & $+2.4$ & 17.6 & 0.792 & 72.2 & 50.3M & 1.1\% \\
\midrule
Question & 0.8B & unedited & 0 & 44.3 & 0.0 & 93.2 & 0.331 & 50.0 & 0 & 0\% \\
 & & random edits & 18 & 42.4 & $-2.0$ & 42.0 & 0.403 & 50.0 & 2.1M & 1.9$\times$ \\
 & & RSI baseline & 0 & 44.3 & 0.0 & 93.2 & 0.331 & 50.0 & 0 & 0\% \\
 & & HindsightEdit (ours) & 0 & 44.3 & 0.0 & 93.2 & 0.331 & 50.0 & 0 & 0\% \\
 & & ForesightEdit (ours) & 0 & 44.3 & 0.0 & 93.2 & 0.331 & 50.0 & 0 & 0\% \\
\cmidrule(l){2-11}
 & 4B & unedited & 0 & 70.9 & 0.0 & 16.1 & 0.876 & 79.5 & 0 & 0\% \\
 & & random edits & 12 & 72.3 & $+1.3$ & 17.6 & 0.877 & 80.0 & 0.5M & 13\% \\
 & & RSI baseline & 11 & 80.2 & $\mathbf{+9.3}$ & 35.5 & 0.882 & 80.1 & 10.5M & 88\% \\
 & & HindsightEdit (ours) & 8 & 74.8 & $+3.9$ & 21.0 & 0.879 & 80.2 & 23.6M & 1.7$\times$ \\
 & & ForesightEdit (ours) & 14 & 71.4 & $+0.5$ & 16.5 & 0.877 & 79.8 & 2{,}560 & 0.1\% \\
\cmidrule(l){2-11}
 & 9B & unedited & 0 & 69.9 & 0.0 & 12.4 & 0.922 & 84.4 & 0 & 0\% \\
 & & random edits & 20 & 74.6 & $+4.7$ & 16.0 & 0.923 & 84.9 & 3.1M & 17\% \\
 & & RSI baseline & 20 & 70.2 & $+0.3$ & 12.7 & 0.921 & 84.5 & 4.3M & 2.3\% \\
 & & HindsightEdit (ours) & 18 & 75.6 & $\mathbf{+5.7}$ & 17.1 & 0.924 & 85.0 & 5.5M & 24\% \\
 & & ForesightEdit (ours) & 8 & 83.9 & $\mathbf{+14.1}$ & 37.5 & 0.917 & 84.4 & 50.3M & 69\% \\